\documentclass{article}

\PassOptionsToPackage{table,dvipsnames}{xcolor}

\usepackage{microtype}
\usepackage{graphicx}
\usepackage{subcaption}
\usepackage{booktabs}
\usepackage{multirow}
\usepackage{pifont}
\usepackage{enumitem}

\usepackage{hyperref}

\usepackage[preprint]{icml2027}
\usepackage{etoolbox}
\makeatletter
\patchcmd{\printAffiliationsAndNotice}{{\bf AUTHORERR: Missing \textbackslash{}icmlcorrespondingauthor.}}{}{}{}
\makeatother

\usepackage{amsmath}
\usepackage{amssymb}
\usepackage{mathtools}
\usepackage{amsthm}

\usepackage[capitalize,noabbrev]{cleveref}

\theoremstyle{plain}

\theoremstyle{definition}

\theoremstyle{remark}

\usepackage{placeins}

\definecolor{customyellow}{HTML}{FFF0C1}
\definecolor{rankone}{HTML}{7DC6A6}
\definecolor{ranktwo}{HTML}{B4DFC9}
\definecolor{rankthree}{HTML}{DCF0E4}
\definecolor{darksalmon}{rgb}{0.98, 0.44, 0.26}
\definecolor{green(pigment)}{rgb}{0.0, 0.65, 0.31}
\newcommand{\greenup}[1]{$_{\color{green(pigment)}\uparrow #1}$}

\newcommand{\ourmethod}{\textup{\textsc{ImpliRead}}}
\newcommand{\ourdata}{\textup{\textsc{ImpliMem}}}

\icmltitlerunning{Let the Request Read the Memory}

\begin{document}

\twocolumn[
  \icmltitle{Let the Request Read the Memory: Affordable Joint Computation for Implicit Memory Retrieval}

  \icmlsetsymbol{equal}{*}

  \icmlsetsymbol{corr}{$\dagger$}
  \begin{icmlauthorlist}
    \icmlauthor{Zitong Shi}{nus}
    \icmlauthor{Yixuan Tang}{nus,corr}
    \icmlauthor{Anthony Kum Hoe Tung}{nus}
  \end{icmlauthorlist}

  \icmlaffiliation{nus}{National University of Singapore, Singapore}

  \icmlkeywords{Memory Retrieval, Long-Term Conversational Memory, Large Language Models, KV Cache}

  \vskip 0.3in
]

\printAffiliationsAndNotice{\textsuperscript{$\dagger$}Corresponding author. }

\begin{abstract}
LLM assistants retrieve a few lines from a growing conversation history for each reply, but the memory a request needs is often relevant through an implication rather than through shared content, so retrievers that rank by similarity miss it. On the data side, current benchmarks insert LLM-written cues into human chat, so a cue can be found by its style without reading the request. On the method side, retrievers that encode the request and each memory apart miss links that appear only when both are read together, while rerankers run a full LLM pass per memory. We build \ourdata{}, 9.4K synthetic requests whose memories share one style and whose hard negatives are facts of the same kind, so the needed memory can only be found through the request. We also propose \ourmethod{}, which writes each memory once as the per-layer KV states of a frozen LLM and lets the request read them twice: a list read screens many memories in one pass, and a joint read asks whether each surviving candidate should change the reply, so joint reading is paid only for screened candidates. On 927 implicit test cases from LoCoMo-Plus and InMind, the reader answers 70.66\% correctly with \ourmethod{}, against 44.34\% with the strongest off-the-shelf model and 68.39\% with Qwen3-Reranker-8B fine-tuned on \ourdata{}, at 0.36x that reranker's latency and 0.10x its FLOPs, and \ourmethod{} is slightly more accurate on LoCoMo QA (70.58\% vs.\ 70.25\%).
\end{abstract}

\section{Introduction}
\label{sec:intro}

\begin{figure*}[t]
\centering
\includegraphics[width=\textwidth]{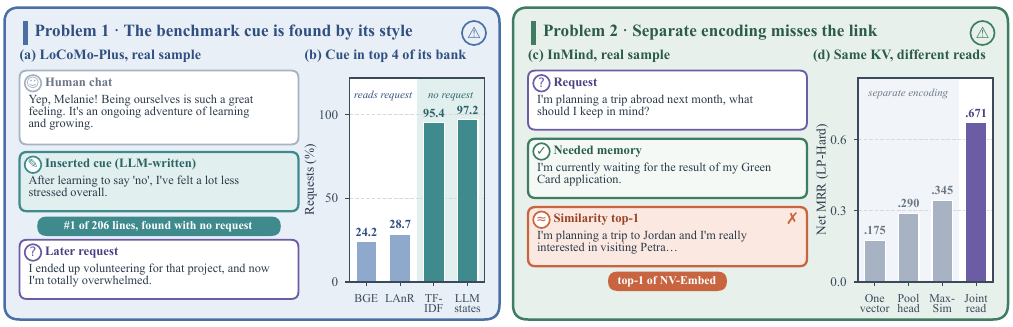}
\caption{\small The benchmark cue is found without the request, and the implicit link surfaces only under a joint read. (a) A real LoCoMo-Plus cue among human chat. (b) Share of LoCoMo-Plus requests whose cue is among the top four lines of its bank, for retrievers that read the request and for classifiers that never see it (TF-IDF, and a classifier on frozen LLM states). (c) A real InMind request, the memory it needs and the top-1 line of NV-Embed-v2. (d) Net MRR on LoCoMo-Plus-Hard (MRR with the real request minus MRR with another request) when the same frozen KV states are scored by separate encoding or by a joint read.}
\label{fig:obs}
\end{figure*}

Large language model (LLM) assistants increasingly keep a long-term memory of their conversations with a user, so that later replies can take earlier facts, preferences and plans into account~\citep{packer2023memgpt,zhong2024memorybank,chhikara2025mem0,xu2025amem,rasmussen2025zep}. The history soon outgrows the prompt, so such systems store it as a bank of memory lines and retrieve a few lines for each new request. The reply can only use what is retrieved, so retrieval bounds the quality of the whole system.

Retrieval works well when the needed memory shares content with the request. It often fails when the memory is relevant through an implication instead. Consider a user who mentioned knee surgery last month and now asks for beginner climbing sessions this weekend. A helpful reply must take the recovering knee into account, yet the two lines share no content words. Many other memories about sports, weekend plans or friends look at least as similar to the request, so a retriever that ranks by similarity tends to return them instead. We call this setting \emph{implicit memory retrieval}, as studied by LoCoMo-Plus and InMind~\citep{li2026locomoplus,li2026inmind}. The gap is large. With off-the-shelf retrievers, the reader answers up to 97.60\% of the InMind requests that ask about a fact category directly, but at most 40.80\% of the implicit requests that rely on the same facts (\cref{sec:exp_main}).

Progress on this problem is limited on two sides. The first is the data. Current benchmarks insert LLM-written cues into human chat, so each cue differs in style from the lines around it. In \cref{fig:obs}(a), the cue is a polished first-person statement among casual chat, and a TF-IDF classifier ranks it first among 206 lines without seeing the request. Over all LoCoMo-Plus requests, such a classifier places the cue among the top four lines for 95\% of the requests, while the two retrievers in \cref{fig:obs}(b) that read the request reach only 24--29\%. A high score on such data does not show that the request was read, and training data built the same way would teach the same shortcut. To remove it, we build \textbf{\ourdata{}}, a synthetic dataset of 9.4K requests. Every memory is a personal fact in the user's voice, so all memories share one style. The hard negatives are facts of the same kind, such as \emph{twin} facts about the same person that each serve a different request. Without the request, a classifier on \ourdata{} is at chance, so the needed memory can only be found by reading the request.

The second side is the method. Dense and late-interaction retrievers~\citep{karpukhin2020dpr,khattab2020colbert,chen2024bgem3,lee2025nvembed,zhang2025qwen3embedding} encode the request and each memory separately, so the link must already be visible in representations computed apart. In \cref{fig:obs}(c), NV-Embed-v2 ranks a planned visit to Petra first for a request about a trip abroad, while the needed memory is a pending Green Card application. Fine-tuning on implicit pairs helps, but the encoding of a memory still cannot depend on the request it will serve. Latent-retrieval and online-memory methods~\citep{behrouz2024titans,nt2026lanr,zheng2026latentrag,lei2026deltamem} also compute the memory side without the request. Write-time annotation and query rewriting~\citep{gao2023hyde,xu2025amem,park2026kumiho} pay an LLM call per memory or per request and cover only the links they generate. LLM rerankers~\citep{nogueira2020monot5,sun2023rankgpt,zhuang2024beyondyesno} read the request and a memory together, but they read every pair from scratch, which is costly over a large bank. This leads to our central question. \emph{How can retrieval use the association that an LLM forms when it reads a request and a memory together, while staying affordable over a large bank?}

Our starting observation is that the LLM already holds this association, but it surfaces only under joint computation. With the same frozen KV states and the same training data, scoring a memory by a single vector, a pooling head or token-level MaxSim reaches a net MRR of at most .345 on LoCoMo-Plus-Hard, while letting the request read the memory inside the model reaches .671 (\cref{fig:obs}(d)). We therefore keep every memory as the per-layer key--value (KV) states of the unchanged LLM and move all learning to the request side. We propose \textbf{\ourmethod{}}, which writes each memory once with a frozen Qwen3-8B and lets the request read it twice through LoRA adapters~\citep{hu2022lora}. A \emph{list read} lets the request attend to blocks of up to 32 cached memories in one pass and keeps the 128 with the highest attention score. A \emph{joint read} then reads each candidate and asks whether the reply should change because of it. Its relevance score selects the five memories given to the reader. Both reads reuse the states written once, so joint computation grows with the number of screened candidates rather than with the size of the bank. Our main contributions are as follows.

\begin{description}[leftmargin=0pt, labelindent=0pt, itemsep=1pt, topsep=2pt]
\item[\ding{182} \textbf{\textit{Problem insight.}}] We show that current implicit-memory benchmarks can be solved by style: a request-blind classifier puts the LoCoMo-Plus cue in the top four for 95\% of the requests. We also show that the implicit link surfaces under joint computation. On the same frozen KV states, a joint read nearly doubles the net MRR of the best separate-encoding score (.671 vs.\ .345).
\item[\ding{183} \textbf{\textit{Technical solution.}}] We build \ourdata{}, whose memories share one style and whose hard negatives are facts of the same kind. We design \ourmethod{}, which writes each memory's per-layer KV states once with a frozen LLM and scores them with two request-side reads of increasing cost, a list read for screening and a joint read for selection.
\item[\ding{184} \textbf{\textit{Empirical validation.}}] Trained only on \ourdata{}, which is filtered against the benchmark requests, \ourmethod{} gives the highest retrieval MRR on LoCoMo-Plus, LoCoMo-Plus-Hard and both InMind sets, and its MRR falls from 74.44 to 8.05 when another user's request replaces the real one. End to end, it answers 70.66\% of the implicit test cases, above every baseline retrained on \ourdata{}, the strongest being Qwen3-Reranker-8B (68.39\%), at 0.36x its latency and 0.10x its FLOPs. It stays slightly ahead on LoCoMo QA (70.58\% vs.\ 70.25\%).
\end{description}
\section{Related Work}
\label{sec:related}

\begin{figure*}[t]
\centering
\includegraphics[width=\textwidth]{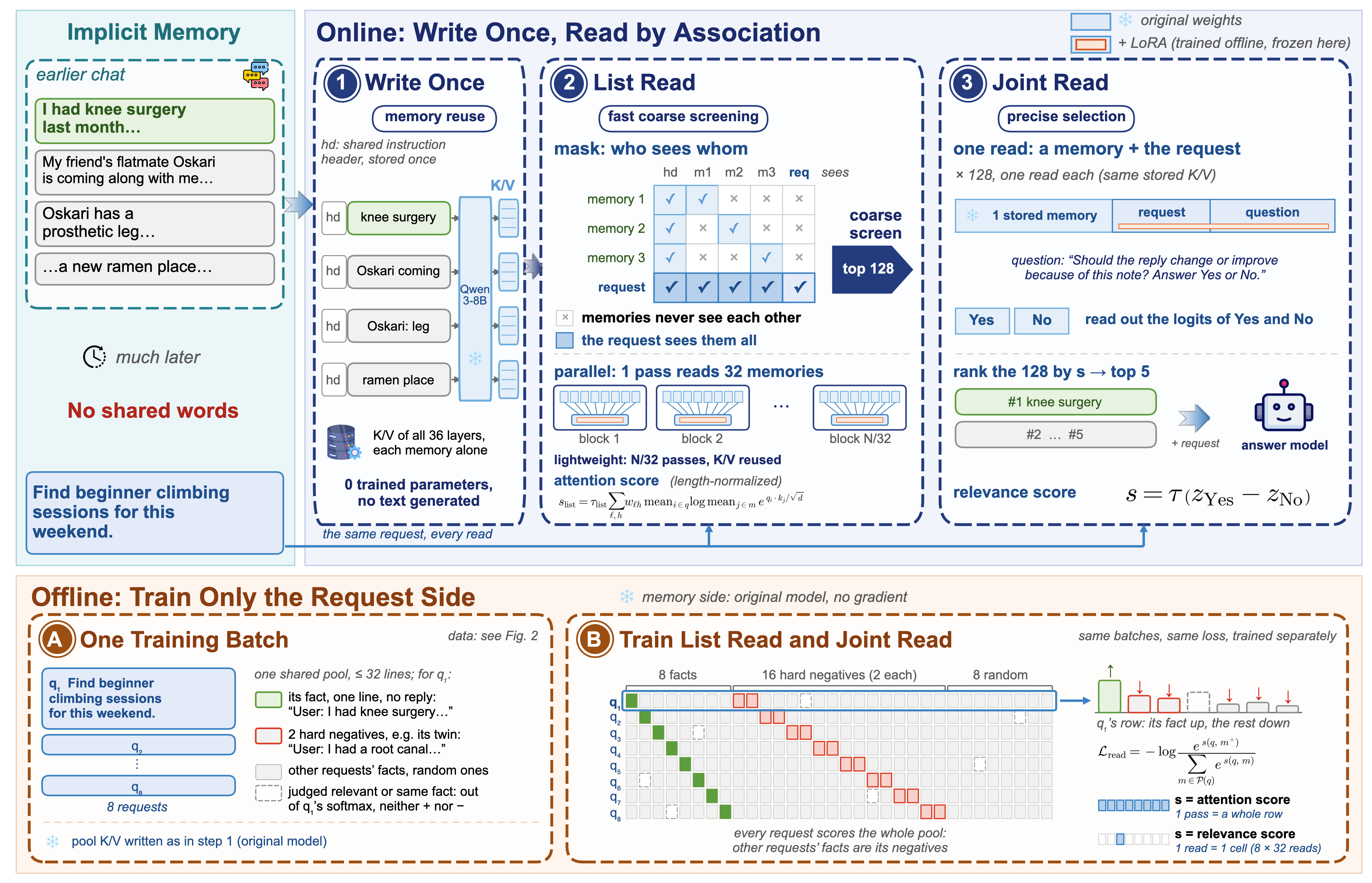}
\caption{\small \ourmethod{} writes each memory once and reads it twice, shown on a request that shares no content words with the memory it needs (knee surgery). \emph{Online} (top): \ding{172} Write once: the frozen Qwen3-8B encodes each memory alone and stores its KV states at every layer. \ding{173} List read: in one pass the request attends to a block of up to 32 memories that never see each other, and the top 128 by attention score are kept. \ding{174} Joint read: the request reads each candidate with a Yes/No question, the relevance score $s=\tau(z_{\mathrm{Yes}}-z_{\mathrm{No}})$ ranks the 128 candidates, and the top 5 go to the reader. Both reads reuse the states of \ding{172}, so joint computation is paid only for screened candidates. \emph{Offline} (bottom): only request-side parameters are trained. (A) Eight requests share a pool of their facts, two hard negatives each (e.g.\ a twin fact) and random lines. (B) Both reads are trained separately with the same pool softmax loss, so each request ranks its own fact above the facts of the others.}
\label{fig:framework}
\end{figure*}

\textbf{Long-term conversational memory.} Benchmarks for conversational memory test whether an assistant can use facts from long multi-session histories~\citep{xu2022msc,maharana2024locomo,wu2025longmemeval}. Most of their questions ask for a stored fact explicitly. LoCoMo-Plus~\citep{li2026locomoplus} and InMind~\citep{li2026inmind} instead pair an earlier cue with a later request that depends on it through a causal, state, goal or value link. Memory systems organise the history as paged context~\citep{packer2023memgpt}, scored and decayed records~\citep{zhong2024memorybank}, extracted and updated facts~\citep{chhikara2025mem0}, linked notes~\citep{xu2025amem} or temporal knowledge graphs~\citep{rasmussen2025zep,park2026kumiho}. They improve how memories are stored and updated, but still find memories by similarity search or an LLM call over text. Our work targets this retrieval step and can serve as the retriever inside such systems.

\textbf{Retrieval and reranking.} Sparse and dense retrievers~\citep{robertson2009bm25,karpukhin2020dpr,chen2024bgem3,lee2025nvembed,zhang2025qwen3embedding} and late-interaction models~\citep{khattab2020colbert} encode the request and each document separately, which makes search over a large index cheap. Cross-encoders and LLM rerankers read the pair together and are more accurate~\citep{nogueira2019passage,nogueira2020monot5,sun2023rankgpt,qin2024prp,zhuang2024beyondyesno}, at the cost of one forward pass per candidate. Reasoning-intensive retrieval shows that surface similarity fails when relevance requires inference~\citep{su2025bright}, and query rewriting~\citep{gao2023hyde} or interleaving retrieval with reasoning~\citep{trivedi2023ircot} add generated text to bridge the gap. MemSifter~\citep{tan2026memsifter} offloads memory retrieval to a small proxy LLM that reasons over the raw history before ranking it, trained with rewards from the downstream task outcome. \ourmethod{} keeps the accuracy of joint reading but reuses the cached memory states across reads. It screens many memories in one list-read pass and generates no intermediate text.

\textbf{Hidden-state and parametric memory.} Another line keeps memory inside the model. Memorizing Transformers~\citep{wu2022memorizing} retrieve cached key--value pairs with $k$NN attention. Recurrent, compressive and test-time memories~\citep{bulatov2022rmt,munkhdalai2024infini,behrouz2024titans} carry a fixed-size state across segments, and delta-rule updates~\citep{yang2024deltanet,yang2025gateddeltanet} keep it from being overwritten. $\delta$-mem~\citep{lei2026deltamem} writes the history of a frozen LLM into such an online state, MemT~\citep{memtensor2026memt} builds the memory into the base model, and ICAE~\citep{ge2024icae} compresses context into memory slots. Latent-retrieval methods use LLM hidden states as retrieval vectors~\citep{nt2026lanr,zheng2026latentrag}. These approaches compute the memory representation without the request or compress it into a fixed budget. \ourmethod{} also keeps memories inside the model, as per-layer KV states, but lets the request attend to them at every layer.

\textbf{Precomputed KV caches.} Retrieval-augmented generation systems also store the KV states of text chunks ahead of time and reuse them when generating, so that retrieved text need not be re-encoded for every request. TurboRAG~\citep{lu2025turborag} and Block-Attention~\citep{sun2024blockattention} encode each chunk independently and re-position its keys when chunks are concatenated, and CacheBlend~\citep{yao2025cacheblend} recomputes a small subset of tokens to restore attention across chunks. Unlike these methods, which reuse cached states to speed up the reader after retrieval, \ourmethod{} reuses them for retrieval itself: the request reads the cached states of many candidate memories to decide which of them the reader should see.

\section{Problem Formulation}
\label{sec:problem}

\textbf{Memory bank and request.} A conversation history is stored as a memory bank $\mathcal{M}=\{m_1,\dots,m_N\}$, where each memory $m_i$ is one line of the history, such as a user utterance. A new request $q$ arrives after the bank has been written. A subset $\mathcal{G}(q)\subseteq\mathcal{M}$ of gold memories contains the information that a good reply to $q$ must take into account. A retriever scores every memory with $s(q,m_i)$ and returns the top-$k$ memories $\mathcal{R}_k(q)$, from which a reader LLM produces the reply. Retrieval succeeds when the gold memories enter $\mathcal{R}_k(q)$.

\textbf{Implicit dependence.} We call the dependence of $q$ on $m\in\mathcal{G}(q)$ \emph{implicit} when $m$ is relevant to $q$ through an implication, such as a cause, a state, a goal or a value, rather than through shared content. The two may still share a topic, but the shared topic is not what makes $m$ relevant, as in the cue--trigger pairs of LoCoMo-Plus~\citep{li2026locomoplus}. In the example of \cref{sec:intro}, a request for beginner climbing sessions depends on the memory of a recent knee surgery. Many other memories in $\mathcal{M}$ can look closer to $q$, for example other facts about sports, weekend plans or friends. A \emph{direct} request, in contrast, is relevant to the memory it needs through shared content, for example by asking for the fact or its category.

\textbf{Independent encoding and joint computation.} Let $f$ be a decoder-only LLM with $L$ layers. Most retrievers use \emph{independent encoding}, $s(q,m)=\langle e(q),e(m)\rangle$, where the memory vector $e(m)$ is computed without $q$. An implicit link that appears only when the model relates the two texts cannot be expressed in such a score unless both vectors already anticipate it. \emph{Joint computation} instead lets the request read the memory inside $f$, so that each layer of the request can attend to the representation of the memory. We write $\mathbf{K}^{(l)}(m),\mathbf{V}^{(l)}(m)\in\mathbb{R}^{|m|\times d}$ for the keys and values of $m$ at layer $l$, with $|m|$ tokens and width $d$ (heads omitted). The bank is written before any request arrives, so these states can depend only on $m$, while the request side can depend on both.

\textbf{Requirements.} A retriever for this setting should (i) score memories through joint computation with the request, since independent encoding misses implicit links, (ii) not pay one full LLM pass per memory, since the bank can hold thousands of lines, and (iii) tell the needed memory apart from facts of the same kind that would serve a different request. \Cref{sec:method} meets (i) and (ii) with two reads of the same cached memory states, and (iii) with a training objective that ranks each request's memory against the facts of other requests.

\section{Methodology}
\label{sec:method}

\subsection{Overview}
\label{sec:overview}

\Cref{fig:framework} gives an overview. The key idea of \ourmethod{} is to keep each memory in the form that the LLM itself produces when it reads the memory, and to let the request read these states twice with increasing depth. The unchanged backbone encodes every memory once and stores its per-layer keys and values. A \emph{list read} lets the request attend to a block of cached memories in a single pass and screens the bank down to a small candidate set by attention score (\cref{sec:listread}). A \emph{joint read} then lets the request read each candidate and asks whether the reply should change because of it. The Yes--No logit difference ranks the candidates, and the top five go to the reader (\cref{sec:jointread}). Both reads are request-side LoRA adapters trained with a shared contrastive objective on synthetic data, while the memory side stays frozen (\cref{sec:training}).

\subsection{Fast Coarse Screening by List Read}
\label{sec:listread}

\textbf{Motivation.} Joint computation is accurate but expensive when every memory needs its own forward pass. The first read must therefore cover the whole bank cheaply while still letting the request attend to the internal states of each memory. It need not rank the gold memory first, only keep it among the top 128 candidates.

\textbf{Writing memories once.} Let $f_\theta$ be the backbone with $L$ layers and $H$ heads per layer, and let $h$ be a fixed instruction header that describes the task. Each memory is encoded alone after the header by the original weights $\theta$,
\begin{equation}
\big(\mathbf{K}^{(l)}(m),\mathbf{V}^{(l)}(m)\big)_{l=1}^{L} = f_\theta\big([h;\,m]\big),
\label{eq:write}
\end{equation}
and the keys and values of the memory tokens are stored for all $L$ layers. This write involves no request, no LoRA and no generated text. It happens once per memory, and all later reads reuse these states as a prefix.

\textbf{Mechanism.} The list read places a block $\mathcal{B}$ of up to 32 memories before the request part $\tilde q$, which consists of the request and the question used by the later reads. An attention mask lets each memory see only the header and itself, while the request sees the header, all memories in the block and its own preceding tokens. Because each memory was encoded alone, the block is a set rather than a sequence. We therefore right-align every memory so that it ends at the same position before the request, rotating its cached keys by the corresponding RoPE offset while leaving its values unchanged. Scores from different blocks are then comparable, and the order of memories within a block has no effect. For head $(l,\eta)$, let $a^{(l,\eta)}_{ij}=\mathbf{q}^{(l,\eta)}_i\cdot\mathbf{k}^{(l,\eta)}_j/\sqrt{d_h}$, where $\mathbf{q}^{(l,\eta)}_i$ is the query of request token $i$, computed with the list-read LoRA $\phi_{\mathrm{list}}$, $\mathbf{k}^{(l,\eta)}_j$ is the stored key of memory token $j$ and $d_h$ is the head width. The attention score of memory $m\in\mathcal{B}$ is
\begin{equation}
s_{\mathrm{list}}(q,m)=\tfrac{\tau_{\mathrm{list}}}{LH}\sum_{l,\eta} \tfrac{w_{l\eta}}{|\tilde q|}\sum_{i\in\tilde q}\log\Big(\tfrac{1}{|m|}\sum_{j\in m}e^{a^{(l,\eta)}_{ij}}\Big),
\label{eq:slist}
\end{equation}
where $w\in\mathbb{R}^{L\times H}$ is a learned head weight and $\tau_{\mathrm{list}}$ a learned temperature. The inner term is a log-mean-exp of the attention logits over the memory's tokens. It grows with the attention that the request token gives the memory, and the mean over $|m|$ removes the advantage that long memories would otherwise gain from having more tokens. One forward pass scores all memories of a block, so screening a bank of $N$ memories takes $\lceil N/32\rceil$ passes. We keep the 128 memories with the highest attention score as candidates for the joint read.

\subsection{Precise Selection by Joint Read}
\label{sec:jointread}

\textbf{Motivation.} The attention score summarises where the request looks, but it does not ask the model whether a memory matters for the reply. Implicit links are judged by their consequence: a memory is relevant when an assistant who remembers it would answer differently. The second read turns this criterion into the score.

\textbf{Mechanism.} For each candidate $m$, the request part $\tilde q$ reads the stored states of $m$ as a prefix through the joint-read LoRA $\phi_{\mathrm{rel}}$. The request part ends with the question ``Should the reply change or improve because of this note? Answer Yes or No.'' The relevance score is the scaled difference between the logits of the two answers at the last position,
\begin{equation}
s_{\mathrm{rel}}(q,m)=\tau_{\mathrm{rel}}\big(z_{\mathrm{Yes}}(q,m)-z_{\mathrm{No}}(q,m)\big).
\label{eq:srel}
\end{equation}
At every layer, the request attends to the memory's states of that layer, so the decision is formed by joint computation through the whole depth of the model rather than by comparing two final vectors. The memory states are those of \cref{eq:write}, so this read costs one request-side pass per candidate and does not re-encode the memory. The 128 candidates are re-ranked by $s_{\mathrm{rel}}$, and the five with the highest relevance score are given to the reader. Joint computation thus grows with the 128 screened candidates rather than with the size of the bank.

\subsection{Training}
\label{sec:training}

\textbf{Training data.} Both reads are trained on \ourdata{}. Each training request comes with the memory line it depends on, written in the user's voice, and the memory lines of all synthetic conversations serve as negatives. Most requests are implicit and cover seven relation types (identity or situation, causal, state, knowledge bridge, goal, preference and value), and direct requests that recall a fact or ask about its category are mixed in. \emph{Twin} requests pair two facts of the same kind about the same person, each relevant to only one of two narrow requests, so a fact's type alone cannot identify the right memory. The requests and memory lines are written and checked by LLMs, and an LLM judge rates the candidates retrieved for each request. Lines it considers useful are never negatives.

\textbf{Objective.} Training uses pools shared by eight requests. A pool contains each request's positive memory, two hard negatives per request and eight random memories from the bank, about 32 lines in total. Let $\mathcal{P}(q)$ be the positives of request $q$, $\mathcal{Q}$ the pool, and $\mathcal{A}(q)$ the masked lines, namely memories rated useful by the judge and lines of the same fact group. The loss is a multi-positive softmax cross-entropy,
\begin{equation}
\mathcal{L}_{\mathrm{read}}(q)=\log\!\!\sum_{m\in\mathcal{Q}\setminus\mathcal{A}(q)}\!\! e^{s(q,m)}-\log\!\!\sum_{m\in\mathcal{P}(q)}\!\! e^{s(q,m)}.
\label{eq:lread}
\end{equation}
The list read optimises \cref{eq:lread} with $s=s_{\mathrm{list}}$ over $\phi_{\mathrm{list}}$, $w$ and $\tau_{\mathrm{list}}$, and the joint read with $s=s_{\mathrm{rel}}$ over $\phi_{\mathrm{rel}}$ and $\tau_{\mathrm{rel}}$. Since the other requests' positives share the pool, every request learns to prefer its own memory over facts that are relevant to someone else.

\textbf{Implementation.} Both reads use Qwen3-8B~\citep{yang2025qwen3} with thinking disabled. Each LoRA has rank 64 and is applied to all attention and MLP projections of the request side, and the memory states are never updated. After the training above, the joint-read adapter is trained for 120 more updates on harder pools mined from its own ranking~\citep{xiong2021ance} and then averaged 0.5/0.5 with the original adapter~\citep{wortsman2022wiseft}.

\subsection{Online Cost and Storage}
\label{sec:cost}

For a bank of $N$ memories, an LLM reranker runs one forward pass over the request and each memory, so it processes about $N(|q|+|m|)$ tokens per request, where $|m|$ is the mean memory length. \ourmethod{} never re-encodes a memory online. The list read processes the request part $\tilde q$ once per block, in $\lceil N/32\rceil$ passes, and the joint read processes it once for each of the $K{=}128$ candidates. Its online work is therefore about $(\lceil N/32\rceil + K)\,|\tilde q|$ request tokens, each attending to cached memory states instead of recomputing them. The price of writing once is storage. The bank keeps the keys and values of every memory token at every layer, which for Qwen3-8B (36 layers, 8 key--value heads of width 128) is about 144\,KB per token in bfloat16. A 20-token memory thus takes about 3\,MB, against a few kilobytes for a dense embedding.

\section{Experiments}
\label{sec:exp}

\begin{table*}[t]
\caption{\small End-to-end answer accuracy ($\times100$) and online cost per request. \ourmethod{} (yellow row) has the highest overall accuracy on both sides at about a third of the fine-tuned reranker's latency. LP-H, LP, IM-I and IM-D denote LoCoMo-Plus-Hard, LoCoMo-Plus, InMind implicit and InMind direct. Shading marks the top three of each accuracy column, with the best in bold and the second underlined. Columns and cost are defined in \cref{sec:exp_setup}. Analysis in \cref{sec:exp_main}.}
\label{tab:main}
\centering
\scriptsize
\setlength\tabcolsep{2pt}
\renewcommand\arraystretch{1.2}
\begin{tabular}{l|c||ccc|c|cc||c|cccc|c|cc}
\toprule
\rowcolor{CadetBlue!20}
 & & \multicolumn{6}{c||}{Implicit memory requests (accuracy $\uparrow$ | cost $\downarrow$)} & \multicolumn{8}{c}{Direct memory questions (accuracy $\uparrow$ | cost $\downarrow$)} \\
\rowcolor{CadetBlue!20}
\multirow{-2}{*}{Method} & \multirow{-2}{*}{Training data} & LP-H & LP & IM-I & All & Latency & FLOPs & IM-D & Single & Multi & Temp. & Open & All & Latency & FLOPs \\
\hline\hline
\multicolumn{16}{l}{\textcolor{gray!100}{\textit{Reference}}} \\
\rowcolor{gray!10}
No memory & -- & 9.73 & 10.72 & 3.20 & 9.28 &  &  & 11.20 & 26.55 & 17.86 & 5.61 & 33.70 & 21.00 &  &  \\
\rowcolor{white}
Gold lines (reference) & -- & 89.28 & 89.53 & 100.00 & 90.83 &  &  & 96.00 & 87.62 & 77.86 & 54.52 & 66.30 & 77.63 &  &  \\
\hline
\multicolumn{16}{l}{\textcolor{gray!100}{\textit{Online memory}}} \\
\rowcolor{gray!10}
$\delta$-mem (full history) & original & 17.46 & 25.44 & 1.60 & 18.77 & 1.26x & 0.47x & 50.40 & \cellcolor{ranktwo}\underline{86.07} & 66.79 & 23.99 & 39.13 & 66.73 & 0.52x & 0.24x \\
\rowcolor{white}
$\delta$-mem (full history) & \ourdata{} & 20.20 & 26.43 & 2.40 & 20.50 & 1.26x & 0.47x & 46.40 & \cellcolor{rankone}$\mathbf{87.14}$ & \cellcolor{rankthree}68.21 & 29.91 & 36.96 & 68.69 & 0.52x & 0.24x \\
\rowcolor{gray!10}
ICAE (last 5{,}120 tokens) & original & 11.97 & 9.98 & 5.60 & 10.25 & 0.14x & 0.053x & 15.20 & 17.02 & 15.00 & 4.67 & 32.61 & 15.00 & 0.14x & 0.083x \\
\rowcolor{white}
ICAE (last 5{,}120 tokens) & \ourdata{} & 10.22 & 10.22 & 2.40 & 9.17 & 0.14x & 0.053x & 8.80 & 16.90 & 15.00 & 2.80 & 25.00 & 14.09 & 0.14x & 0.083x \\
\hline
\multicolumn{16}{l}{\textcolor{gray!100}{\textit{Off-the-shelf retrievers}}} \\
\rowcolor{gray!10}
BM25 & original & 8.73 & 7.98 & 3.20 & 7.66 & $<$0.001x & $\approx$0 & 44.00 & 56.90 & 24.64 & 27.10 & 35.87 & 43.51 & $<$0.001x & $\approx$0 \\
\rowcolor{white}
BGE-M3 & original & 12.72 & 19.20 & 10.40 & 15.21 & 0.003x & $<$0.001x & 94.40 & 57.26 & 30.00 & 28.66 & 42.39 & 45.40 & 0.002x & $<$0.001x \\
\rowcolor{gray!10}
Qwen3-Embedding-8B & original & 33.92 & 42.14 & 21.60 & 35.81 & 0.008x & $<$0.001x & 88.80 & 65.24 & 43.93 & 30.22 & 46.74 & 52.90 & 0.008x & $<$0.001x \\
\rowcolor{white}
NV-Embed-v2 & original & 44.39 & 48.13 & 8.80 & 41.21 & 0.009x & $<$0.001x & 90.40 & 76.19 & 51.79 & 34.58 & 45.65 & 61.19 & 0.010x & 0.001x \\
\rowcolor{gray!10}
bge-reranker-v2-m3 & original & 11.97 & 15.46 & 5.60 & 12.62 & 0.052x & 0.037x & 78.40 & 82.02 & 63.21 & 39.88 & 46.74 & 67.65 & 0.043x & 0.038x \\
\rowcolor{white}
Qwen3-Reranker-8B & original & 38.40 & 51.37 & 40.80 & 44.34 & 1.00x & 1.00x & \cellcolor{rankone}$\mathbf{97.60}$ & 82.62 & \cellcolor{rankone}$\mathbf{71.79}$ & \cellcolor{rankthree}40.81 & 46.74 & \cellcolor{rankthree}69.73 & 1.00x & 1.00x \\
\hline
\multicolumn{16}{l}{\textcolor{gray!100}{\textit{Retrievers fine-tuned on \ourdata{}}}} \\
\rowcolor{gray!10}
BGE-M3 & \ourdata{} & 25.44 & 27.93 & 11.20 & 24.60 & 0.003x & $<$0.001x & 80.00 & 50.95 & 21.43 & 25.55 & 45.65 & 39.92 & 0.002x & $<$0.001x \\
\rowcolor{white}
Qwen3-Embedding-8B & \ourdata{} & 56.36 & 58.85 & 56.00 & 57.39 & 0.008x & $<$0.001x & 75.20 & 73.93 & 48.21 & 33.96 & 44.57 & 59.10 & 0.008x & $<$0.001x \\
\rowcolor{gray!10}
NV-Embed-v2 & \ourdata{} & \cellcolor{rankthree}64.84 & \cellcolor{rankthree}68.08 & \cellcolor{rankthree}60.80 & \cellcolor{rankthree}65.70 & 0.009x & $<$0.001x & \cellcolor{rankthree}95.20 & 77.98 & 46.43 & 36.45 & \cellcolor{ranktwo}\underline{50.00} & 61.84 & 0.010x & 0.001x \\
\rowcolor{white}
bge-reranker-v2-m3 & \ourdata{} & 33.67 & 34.41 & 29.60 & 33.44 & 0.052x & 0.037x & \cellcolor{ranktwo}\underline{96.00} & 79.64 & 63.21 & \cellcolor{rankone}$\mathbf{43.61}$ & 46.74 & 67.12 & 0.043x & 0.038x \\
\rowcolor{gray!10}
Qwen3-Reranker-8B & \ourdata{} & \cellcolor{ranktwo}\underline{67.83} & \cellcolor{ranktwo}\underline{70.07} & \cellcolor{rankone}$\mathbf{64.80}$ & \cellcolor{ranktwo}\underline{68.39} & 1.00x & 1.00x & \cellcolor{ranktwo}\underline{96.00} & \cellcolor{rankthree}84.64 & 65.71 & \cellcolor{ranktwo}\underline{42.99} & \cellcolor{rankthree}47.83 & \cellcolor{ranktwo}\underline{70.25} & 1.00x & 1.00x \\
\hline
\multicolumn{16}{l}{\textcolor{gray!100}{\textit{Latent-retrieval methods}}} \\
\rowcolor{gray!10}
LAnR & original & 30.17 & 37.66 & 32.00 & 33.66 & 0.006x & $<$0.001x & 92.00 & 50.71 & 28.57 & 17.45 & 33.70 & 38.68 & 0.006x & $<$0.001x \\
\rowcolor{white}
LAnR & \ourdata{} & 23.94 & 28.18 & 34.40 & 27.18 & 0.006x & $<$0.001x & 89.60 & 58.21 & 29.29 & 27.10 & 39.13 & 45.27 & 0.006x & $<$0.001x \\
\rowcolor{gray!10}
LatentRAG & original & 19.95 & 24.44 & 14.40 & 21.14 & 0.009x & 0.001x & 83.20 & 58.57 & 40.36 & 33.02 & 43.48 & 48.99 & 0.010x & 0.001x \\
\rowcolor{white}
LatentRAG & \ourdata{} & 30.92 & 38.40 & 34.40 & 34.63 & 0.009x & 0.001x & 84.80 & 49.76 & 35.71 & 23.99 & 40.22 & 41.23 & 0.010x & 0.001x \\
\hline
\rowcolor{customyellow}
\ourmethod{} & \ourdata{} & \cellcolor{rankone}$\mathbf{69.33}$ & \cellcolor{rankone}$\mathbf{74.06}$ & \cellcolor{ranktwo}\underline{64.00} & \cellcolor{rankone}$\mathbf{70.66}$ & 0.36x & 0.10x & \cellcolor{ranktwo}\underline{96.00} & 83.93 & \cellcolor{ranktwo}\underline{70.36} & 40.19 & \cellcolor{rankone}$\mathbf{55.43}$ & \cellcolor{rankone}$\mathbf{70.58}$ & 0.38x & 0.10x \\
\bottomrule
\end{tabular}
\end{table*}

We evaluate whether \ourmethod{} helps a language model answer requests that depend on earlier memories, and where the gain comes from. Because \ourmethod{} is trained only on synthetic data, its advantage could come from that data rather than from the method, so we retrain every trainable baseline on \ourdata{}. The experiments answer four questions:
\emph{\textbf{Q1} (End-to-end effectiveness and cost): do the memories retrieved by \ourmethod{} lead to more correct answers than the baselines, at what online cost, and without losing accuracy on direct questions?}
\emph{\textbf{Q2} (Source of the gain): does the advantage persist when every trainable baseline is trained on \ourdata{}?}
\emph{\textbf{Q3} (Retrieval quality): how do the end-to-end differences relate to ranking quality?}
\emph{\textbf{Q4} (Mechanism): how do the two reads contribute, and does retrieval depend on the content of the request?}

\subsection{Experimental Setup}
\label{sec:exp_setup}

\textbf{Benchmarks.} We use five evaluation sets from three benchmarks. \textbf{LoCoMo-Plus}~\citep{li2026locomoplus} inserts cues into LoCoMo conversations and pairs each cue with a later trigger request that depends on it (401 requests). Each request is ranked against the original turns of its conversation plus its own inserted cue lines. \textbf{LoCoMo-Plus-Hard} uses the same 401 requests but ranks each one against the whole conversation with the cues of all its requests inserted, about 40 per conversation. These cues share the style of the gold one, so it cannot be found by style alone. \textbf{InMind}~\citep{li2026inmind} provides 125 personal facts. Each fact has one \emph{implicit} request and one \emph{direct} request that asks about the fact category. Each request is ranked against 486 lines of generic chat plus the two lines that state its fact. For direct questions, whose evidence shares content with the question, we also use the LoCoMo~\citep{maharana2024locomo} QA set. It has 1{,}533 questions in four categories (840 single-hop, 280 multi-hop, 321 temporal and 92 open-domain), and each question is ranked against all turns of its conversation. Adversarial questions are excluded. The three implicit sets give 927 test cases: the 401 LoCoMo-Plus requests ranked against two banks, and the 125 InMind implicit requests.

\textbf{Metrics.} Our primary metric is end-to-end answer accuracy. For every retrieval method, the top five lines it retrieves from the request's candidate pool are given to Qwen3-4B-Instruct-2507, which answers with greedy decoding and a 512-token limit. $\delta$-mem instead follows its official full-history protocol, in which the same reader writes the whole history into its memory state online. A DeepSeek V4.1 Flash judge scores each answer with the official LoCoMo-Plus cognitive-awareness prompt. On LoCoMo QA we follow the evaluation of \citet{memtensor2026memt}: each retrieved line is shown with its session date and speaker, and the same judge labels each answer correct or wrong against the reference answer. We also report the mean reciprocal rank (MRR) of the gold memory. To test whether retrieval uses the request, we score each memory pool with \emph{another user's request} and report the resulting MRR next to the real-request MRR. Their difference is the net MRR. All scores are reported $\times100$. In \cref{tab:main}, \emph{All} pools the 927 implicit test cases and, on the direct side, the 1{,}533 LoCoMo QA questions, with InMind direct reported separately. Online cost is the median latency and FLOPs per request relative to Qwen3-Reranker-8B scoring the whole pool (1.00x).

\textbf{Baselines.} We compare four groups. (i) \emph{Off-the-shelf retrievers and rerankers}: BM25~\citep{robertson2009bm25}, BGE-M3~\citep{chen2024bgem3}, Qwen3-Embedding-8B~\citep{zhang2025qwen3embedding}, NV-Embed-v2~\citep{lee2025nvembed}, bge-reranker-v2-m3~\citep{chen2024bgem3} and Qwen3-Reranker-8B~\citep{zhang2025qwen3embedding}. (ii) \emph{The five neural models among them, fine-tuned on \ourdata{}}, with the requests, positives and hard negatives used by \ourmethod{}. \ourdata{} contains no benchmark text and is filtered against the benchmark requests, but it follows the cue--trigger format of LoCoMo-Plus (\cref{app:overlap}). (iii) \emph{Latent-retrieval methods}, LAnR~\citep{nt2026lanr} and LatentRAG~\citep{zheng2026latentrag}, evaluated with their released or paper-recipe weights and retrained on \ourdata{} with their own recipes. (iv) \emph{Online memory}: $\delta$-mem~\citep{lei2026deltamem}, which writes the history into a fixed-size state, and ICAE~\citep{ge2024icae}, which compresses the last 5{,}120 tokens of the history into memory slots. Neither ranks memories, so both appear only in the end-to-end comparison, with their official weights and with weights trained on \ourdata{}. Two reference rows frame the end-to-end accuracy: \emph{No memory} answers from the request alone, and \emph{Gold lines} gives the reader the labelled evidence lines. In the Training data column of \cref{tab:main}, \emph{original} denotes each method's released weights or own training data, and \ourdata{} denotes retraining on our dataset.

\subsection{End-to-End Results (Q1 and Q2)}
\label{sec:exp_main}

\begin{table*}[t]
\caption{\small The joint read supplies most of the ranking quality, and the ranking depends on the request (MRR, $\times100$). The upper block adds the joint read (relevance score) to the list read (attention score). Arrows give the change, computed before rounding. The lower block scores each pool with another user's request and reports the net MRR, real minus another. Analysis in \cref{sec:exp_analysis}.}
\label{tab:ablation}
\centering
\footnotesize
\setlength\tabcolsep{3pt}
\renewcommand\arraystretch{1.2}
\begin{tabular}{l||ccc|c||c|c}
\toprule
\rowcolor{CadetBlue!20}
 & \multicolumn{4}{c||}{Implicit memory requests} & \multicolumn{2}{c}{Direct memory questions} \\
\rowcolor{CadetBlue!20}
\multirow{-2}{*}{Stage} & LP-H & LP & IM-I & All & IM-D & LoCoMo QA \\
\hline\hline
\multicolumn{7}{l}{\textcolor{gray!100}{\textit{Scoring stages}}} \\
\rowcolor{gray!10}
List read (attention score) & 54.42 & 73.72 & 33.64 & 59.96 & 93.12 & 50.22 \\
\rowcolor{customyellow}
+ Joint read (relevance score) & 71.30\greenup{16.89} & 78.07\greenup{4.35} & 72.90\greenup{39.27} & 74.44\greenup{14.48} & 98.16\greenup{5.04} & 74.47\greenup{24.25} \\
\hline
\multicolumn{7}{l}{\textcolor{gray!100}{\textit{Request dependence}}} \\
\rowcolor{gray!10}
Real request & 71.30 & 78.07 & 72.90 & 74.44 & 98.16 & 74.47 \\
\rowcolor{white}
Another user's request & 4.44 & 6.10 & 25.88 & 8.05 & 22.45 & 1.59 \\
\rowcolor{customyellow}
Net MRR (real $-$ another) & +66.86 & +71.96 & +47.03 & +66.40 & +75.71 & +72.88 \\
\bottomrule
\end{tabular}
\end{table*}

\Cref{tab:main} reports end-to-end answer accuracy. With the five lines retrieved by \ourmethod{}, the reader answers 70.66\% of the 927 implicit test cases, between 9.28\% without memory and 90.83\% with the gold lines. The best off-the-shelf model, Qwen3-Reranker-8B, reaches 44.34\%, 26.32 points lower. With it, the reader answers 97.60\% of the InMind direct requests but only 40.80\% of the implicit requests that rely on the same facts.

Training on \ourdata{} closes much of this gap (Q2), but not all of it. The strongest baseline, Qwen3-Reranker-8B fine-tuned on \ourdata{}, answers 68.39\%, 2.27 points below \ourmethod{}, and the fine-tuned NV-Embed-v2 answers 65.70\%. \ourmethod{} leads the fine-tuned reranker on LoCoMo-Plus (74.06 vs.\ 70.07) and LoCoMo-Plus-Hard (69.33 vs.\ 67.83) and is close on InMind implicit (64.00 vs.\ 64.80). It needs only 0.36x the latency and 0.10x the FLOPs of this reranker, because joint computation covers only the 128 screened candidates. Latent-retrieval methods gain far less from the same data. LatentRAG rises from 21.14\% to 34.63\%, and LAnR falls from 33.66\% to 27.18\%.

The gain on implicit requests costs no overall accuracy on direct questions. On LoCoMo QA, \ourmethod{} answers 70.58\%, slightly above the fine-tuned and off-the-shelf Qwen3 rerankers (70.25\% and 69.73\%). It is the best on open-domain questions (55.43, 5.43 points above the next method) and second on multi-hop ones (70.36, against 71.79 for the off-the-shelf reranker and 65.71 for the fine-tuned one). $\delta$-mem, which reads the whole conversation, is the best on single-hop questions (87.14) but 1.89 points lower overall.

Compressing the history recovers few implicit memories. $\delta$-mem writes the full, untruncated history into its state, yet answers at most 20.50\% of the implicit test cases, about 50 points below \ourmethod{}, at 1.26x the reranker's latency. It helps on InMind direct requests (up to 50.40\%) but not on implicit ones (at most 2.40\%, against 3.20\% without memory). ICAE stays near the no-memory reference (at most 10.25\%). Taken together, \ourdata{} lifts every retriever and reranker baseline on the implicit test cases but is not sufficient. With the same data, compressing the history or encoding memories as latent states recovers few implicit memories, and the two most accurate methods, \ourmethod{} and the fine-tuned Qwen3 reranker, both read each memory jointly with the request.

\subsection{Retrieval Quality (Q3)}
\label{sec:exp_retrieval}

\Cref{tab:retrieval} in \cref{app:retrieval} reports the rankings behind \cref{tab:main}. On implicit requests the leading methods keep their order, and the gaps widen. \ourmethod{} reaches 71.30, 78.07 and 72.90 MRR on LoCoMo-Plus-Hard, LoCoMo-Plus and InMind implicit, 6.85, 3.15 and 7.15 points above the best fine-tuned baseline, and the best InMind direct MRR (98.16). End-to-end gaps are smaller, as expected when the reader receives five lines. On LoCoMo QA, \ourmethod{} has the best multi-hop MRR (73.95) but is slightly below the two Qwen3 rerankers overall (74.47 vs.\ 75.11 and 75.57).

\subsection{Analysis of the Two Reads (Q4)}
\label{sec:exp_analysis}

\textbf{Contribution of each read.} The list read alone is a coarse filter (\cref{tab:ablation}, upper block). Its MRR on InMind implicit is only 33.64, yet it keeps the gold memory among its 128 candidates for 94.40\% of these requests. The joint read then raises MRR on every set, from 33.64 to 72.90 on InMind implicit, from 54.42 to 71.30 on LoCoMo-Plus-Hard and from 50.22 to 74.47 on LoCoMo QA. Most ranking quality thus comes from the joint read, which the list read makes affordable.

\textbf{Dependence on the request.} The lower block of \cref{tab:ablation} keeps each memory pool but replaces the request with another user's request. MRR then falls to 1.59--25.88, so the ranking follows the request rather than request-independent properties of the memories. On LoCoMo-Plus, where a request-blind classifier finds the cue by style for 95\% of the requests, another user's request yields an MRR of only 6.10. The largest residual is on InMind implicit (25.88). Even there, the real request adds 47.03 points.

\section{Limitations}
\label{sec:limitations}

Our study has several limitations. Both reads use a single backbone, Qwen3-8B. Each implicit test case depends on one fact, while real requests may combine several, and the joint read scores every candidate on its own. \ourdata{} is synthetic and follows the cue--trigger format of LoCoMo-Plus (\cref{app:overlap}), so gains on real assistant logs remain to be measured. Finally, per-token KV states take far more space than a dense vector (\cref{sec:cost}), which may limit very large banks.

\section{Conclusion}
\label{sec:conclusion}

We studied implicit memory retrieval, where the memory a request needs is relevant through an implication rather than through shared content. Because current benchmarks can be solved by style, we built \ourdata{}. \ourmethod{} writes every memory once as per-layer KV states of a frozen LLM, screens them with a list read, and selects among the survivors with a joint read that asks whether the reply should change. Trained only on \ourdata{}, it answers 70.66\% of the implicit test cases, above the 68.39\% of the fine-tuned Qwen3-Reranker-8B, at 0.36x its latency and 0.10x its FLOPs, and it stays slightly ahead on LoCoMo QA (70.58\% vs.\ 70.25\%). All results come from one training run per method, and on LoCoMo QA its overall MRR remains slightly below the two Qwen3 rerankers. Future work covers multi-evidence retrieval, updated or deleted memories, and other backbones.

\FloatBarrier

\section*{AI Disclosure Statement}
Generative AI tools, namely large language models (LLMs), were used in this work as follows. As part of the method, LLMs generated and checked the synthetic requests and memory lines of \ourdata{}, including the same-kind facts used as hard negatives, and an LLM judge rated retrieved candidates so that lines it judged useful were never used as negatives (\cref{sec:training}). As part of the evaluation, an LLM judge scored every end-to-end answer with the official LoCoMo-Plus prompt and the MemT protocol (\cref{sec:exp_setup}). The authors also used LLM-based assistants to help write and debug experimental code, to discuss experimental design and the analysis of results, and to draft and revise portions of the manuscript. All AI-assisted outputs were reviewed and verified by the authors, who take full responsibility for the content of the paper.

\section*{Impact Statement}

This paper aims to improve how LLM assistants retrieve information from a user's past conversations. Better retrieval can make assistants more helpful, for example by taking a user's health constraints or stated values into account without being reminded. The same capability raises privacy concerns, since a system that links earlier personal facts to later requests can surface sensitive information in unexpected contexts. Deployed systems should give users control over what is stored and retrieved. Cached KV states are derived from the memory text and should be treated as personal data, so deleting a memory must also delete its cached states. Our training data is fully synthetic and contains no real user data.

\bibliography{references}
\bibliographystyle{icml2027}

\newpage
\appendix
\onecolumn
\section{Appendix}
\label{app:main}

\subsection{Retrieval Quality}
\label{app:retrieval}

\begin{table*}[h]
\caption{\small Retrieval MRR ($\times100$), with the layout, abbreviations and shading of \cref{tab:main}. Costs are as in \cref{tab:main}. Analysis in \Cref{sec:exp_retrieval}.}
\label{tab:retrieval}
\centering
\scriptsize
\setlength\tabcolsep{2pt}
\renewcommand\arraystretch{1.2}
\begin{tabular}{l|c||ccc|c|cc||c|cccc|c|cc}
\toprule
\rowcolor{CadetBlue!20}
 & & \multicolumn{6}{c||}{Implicit memory requests (MRR $\uparrow$ | cost $\downarrow$)} & \multicolumn{8}{c}{Direct memory questions (MRR $\uparrow$ | cost $\downarrow$)} \\
\rowcolor{CadetBlue!20}
\multirow{-2}{*}{Method} & \multirow{-2}{*}{Training data} & LP-H & LP & IM-I & All & Latency & FLOPs & IM-D & Single & Multi & Temp. & Open & All & Latency & FLOPs \\
\hline\hline
\multicolumn{16}{l}{\textcolor{gray!100}{\textit{Off-the-shelf retrievers}}} \\
\rowcolor{gray!10}
BM25 & original & 1.82 & 2.10 & 1.78 & 1.94 & $<$0.001x & $\approx$0 & 36.28 & 42.88 & 21.99 & 43.88 & 20.11 & 37.91 & $<$0.001x & $\approx$0 \\
\rowcolor{white}
BGE-M3 & original & 9.82 & 15.14 & 6.86 & 11.72 & 0.003x & $<$0.001x & 78.21 & 38.60 & 27.81 & 45.21 & 20.90 & 36.95 & 0.002x & $<$0.001x \\
\rowcolor{gray!10}
Qwen3-Embedding-8B & original & 30.33 & 37.59 & 11.79 & 30.97 & 0.008x & $<$0.001x & 80.11 & 49.67 & 42.91 & 50.75 & 31.02 & 47.54 & 0.008x & $<$0.001x \\
\rowcolor{white}
NV-Embed-v2 & original & 36.92 & 46.46 & 5.00 & 36.74 & 0.009x & $<$0.001x & 78.17 & 62.72 & 51.04 & 60.28 & 31.65 & 58.21 & 0.010x & 0.001x \\
\rowcolor{gray!10}
bge-reranker-v2-m3 & original & 9.06 & 13.82 & 4.66 & 10.53 & 0.052x & 0.037x & 63.09 & 72.83 & 64.35 & 73.93 & 34.57 & 69.21 & 0.043x & 0.038x \\
\rowcolor{white}
Qwen3-Reranker-8B & original & 38.89 & 50.38 & 27.43 & 42.32 & 1.00x & 1.00x & 89.51 & \cellcolor{rankone}$\mathbf{77.84}$ & \cellcolor{rankthree}71.27 & \cellcolor{ranktwo}\underline{79.80} & \cellcolor{rankthree}45.53 & \cellcolor{ranktwo}\underline{75.11} & 1.00x & 1.00x \\
\hline
\multicolumn{16}{l}{\textcolor{gray!100}{\textit{Retrievers fine-tuned on \ourdata{}}}} \\
\rowcolor{gray!10}
BGE-M3 & \ourdata{} & 15.86 & 20.12 & 11.42 & 17.10 & 0.003x & $<$0.001x & 71.69 & 31.15 & 18.27 & 31.59 & 17.40 & 28.07 & 0.002x & $<$0.001x \\
\rowcolor{white}
Qwen3-Embedding-8B & \ourdata{} & 54.46 & 62.28 & 54.18 & 57.81 & 0.008x & $<$0.001x & 75.01 & 55.32 & 38.45 & 54.41 & 27.16 & 50.36 & 0.008x & $<$0.001x \\
\rowcolor{gray!10}
NV-Embed-v2 & \ourdata{} & \cellcolor{rankthree}62.32 & \cellcolor{rankthree}70.98 & \cellcolor{rankthree}54.89 & \cellcolor{rankthree}65.06 & 0.009x & $<$0.001x & \cellcolor{rankthree}93.92 & 60.51 & 46.72 & 56.48 & 29.42 & 55.28 & 0.010x & 0.001x \\
\rowcolor{white}
bge-reranker-v2-m3 & \ourdata{} & 23.36 & 29.11 & 20.22 & 25.42 & 0.052x & 0.037x & 91.06 & 72.72 & 65.54 & 75.49 & 36.49 & 69.82 & 0.043x & 0.038x \\
\rowcolor{gray!10}
Qwen3-Reranker-8B & \ourdata{} & \cellcolor{ranktwo}\underline{64.45} & \cellcolor{ranktwo}\underline{74.92} & \cellcolor{ranktwo}\underline{65.75} & \cellcolor{ranktwo}\underline{69.15} & 1.00x & 1.00x & \cellcolor{ranktwo}\underline{95.90} & \cellcolor{ranktwo}\underline{77.74} & \cellcolor{ranktwo}\underline{72.32} & \cellcolor{rankone}$\mathbf{81.08}$ & \cellcolor{rankone}$\mathbf{46.48}$ & \cellcolor{rankone}$\mathbf{75.57}$ & 1.00x & 1.00x \\
\hline
\multicolumn{16}{l}{\textcolor{gray!100}{\textit{Latent-retrieval methods}}} \\
\rowcolor{gray!10}
LAnR & original & 23.23 & 31.20 & 24.37 & 26.83 & 0.006x & $<$0.001x & 72.71 & 34.36 & 22.10 & 24.78 & 16.83 & 29.06 & 0.006x & $<$0.001x \\
\rowcolor{white}
LAnR & \ourdata{} & 20.81 & 25.08 & 23.58 & 23.03 & 0.006x & $<$0.001x & 62.71 & 37.67 & 24.15 & 42.61 & 23.09 & 35.36 & 0.006x & $<$0.001x \\
\rowcolor{gray!10}
LatentRAG & original & 13.69 & 18.76 & 10.38 & 15.44 & 0.009x & 0.001x & 67.13 & 44.68 & 44.66 & 57.70 & 30.86 & 46.57 & 0.010x & 0.001x \\
\rowcolor{white}
LatentRAG & \ourdata{} & 29.04 & 37.38 & 25.53 & 32.17 & 0.009x & 0.001x & 72.77 & 32.26 & 34.86 & 35.38 & 22.62 & 32.81 & 0.010x & 0.001x \\
\hline
\rowcolor{customyellow}
\ourmethod{} & \ourdata{} & \cellcolor{rankone}$\mathbf{71.30}$ & \cellcolor{rankone}$\mathbf{78.07}$ & \cellcolor{rankone}$\mathbf{72.90}$ & \cellcolor{rankone}$\mathbf{74.44}$ & 0.36x & 0.10x & \cellcolor{rankone}$\mathbf{98.16}$ & \cellcolor{rankthree}76.51 & \cellcolor{rankone}$\mathbf{73.95}$ & \cellcolor{rankthree}77.61 & \cellcolor{ranktwo}\underline{46.39} & \cellcolor{rankthree}74.47 & 0.38x & 0.10x \\

\bottomrule
\end{tabular}
\end{table*}

\subsection{Training Data and Benchmark Overlap}
\label{app:overlap}

\ourmethod{} and all retrained baselines use only our LLM-synthesised training set (\cref{sec:training}), which contains no benchmark text. During construction, synthetic requests and facts whose Qwen3-Embedding-8B cosine similarity to a benchmark request exceeds about $0.78$ are removed. After this filtering, our implicit requests are about as close to the benchmark requests as generic chat written by the same generators. Their nearest-neighbour similarity is 0.518 vs.\ 0.491 on InMind implicit and 0.509 vs.\ 0.525 on LoCoMo-Plus, against 0.609 and 0.593 within each benchmark. The synthetic task does follow the cue--trigger format of LoCoMo-Plus. We therefore describe our setting as training without benchmark data rather than as unrestricted zero-shot transfer.

\end{document}